\documentclass[10pt,letterpaper]{article}
\usepackage[T1]{fontenc}
\usepackage{lmodern}
\usepackage[letterpaper,textwidth=6.38in,textheight=9.08in,top=0.91in,footskip=28pt]{geometry}
\usepackage{amsmath,amssymb,array,booktabs,tabularx,graphicx,enumitem}
\usepackage{xcolor,tikz}
\DeclareMathSizes{9}{10}{7}{5}
\definecolor{ink}{HTML}{132D41}
\definecolor{sea}{HTML}{006D68}
\definecolor{rust}{HTML}{A44225}
\definecolor{rulegray}{HTML}{B5C3C7}
\usepackage[colorlinks=true,linkcolor=sea,citecolor=sea,urlcolor=sea,bookmarksnumbered=true]{hyperref}
\newcommand{\papertitle}{Do Soft Prompts Reduce Capability Interference in Multi-Teacher On-Policy Distillation?}
\newcommand{\paperauthor}{Rui Su}
\newcommand{\paperorg}{Alibaba}
\title{Do Soft Prompts Reduce Capability Interference in Multi-Teacher On-Policy Distillation?}
\author{Rui Su\\Alibaba}
\date{}
\hypersetup{pdftitle={\papertitle},pdfauthor={\paperauthor},
pdfsubject={A theoretical analysis and evaluation protocol for soft-prompt distillation},
pdfkeywords={on-policy distillation, soft prompts, multi-teacher learning, gradient conflict, negative transfer}}
\newcommand{\KL}{\operatorname{KL}}
\newcommand{\sm}{\operatorname{softmax}}
\newcommand{\diag}{\operatorname{diag}}
\newcommand{\R}{\mathbb{R}}
\newcommand{\cB}{\mathcal{B}}
\newcommand{\cV}{\mathcal{V}}

\newcommand{\T}{^{\top}}
\newcommand{\norm}[1]{\lVert #1\rVert}
\newcommand{\inner}[2]{\langle #1,#2\rangle}
\newcommand{\head}[1]{\par\smallskip\noindent\textbf{#1.}\enspace}
\newcommand{\statement}[2]{\par\medskip\noindent{\color{ink}\textbf{#1\enspace #2.}}\enspace}
\newenvironment{argument}{\par\smallskip\noindent\textit{Proof.}\enspace}{\unskip\nobreak\hfill\rule{1.1ex}{1.1ex}\par\smallskip}
\newcolumntype{Y}{>{\raggedright\arraybackslash}X}
\setlist{leftmargin=1.6em,itemsep=2.5pt,parsep=0pt,topsep=4pt}
\makeatletter
\renewcommand{\section}{\@startsection{section}{1}{0pt}{-2.1ex plus -.4ex minus -.3ex}{.85ex plus .1ex}{\normalfont\large\bfseries\color{ink}}}
\renewcommand{\subsection}{\@startsection{subsection}{2}{0pt}{-1.75ex plus -.3ex minus -.3ex}{.68ex plus .1ex}{\normalfont\normalsize\bfseries\color{ink}}}
\def\ps@paper{\def\@oddhead{\small\color{ink}Rui Su\hfil Soft prompts and multi-teacher interference}\let\@evenhead\@oddhead
\def\@oddfoot{\hfil\small\thepage\hfil}\let\@evenfoot\@oddfoot}
\makeatother
\begin{document}
\thispagestyle{plain}
\begin{center}
{\LARGE\bfseries\color{ink}Do Soft Prompts Reduce Capability Interference\\[3pt]
in Multi-Teacher On-Policy Distillation?\par}
\vspace{9pt}
{\large\bfseries \paperauthor}\par
{\normalsize \paperorg}\par
\end{center}
\vspace{1pt}
\begin{center}
\begin{minipage}{0.93\linewidth}
{\centering\bfseries Abstract\par}
\smallskip
\small\noindent
A student that learns less can also forget less. How can we tell whether a shared soft prompt protects existing skills when several teachers supervise the same student? We study multi-teacher on-policy distillation into one prompt on a frozen language model. At a common policy and on identical prefixes, we restrict the prompt and weight update kernels to logit gradients that sum to zero at each prefix. If both restricted quadratic forms are nonzero, the two updates agree on the sign of first-order transfer for every full-support teacher pair if and only if the forms are positive scalar multiples. Otherwise, either update can exhibit positive transfer while the other exhibits interference. With shared randomness and updates driven only by pooled reverse-KL gradients at sampled prefixes, we construct teacher pairs that produce identical training paths yet opposite signs of pairwise transfer. An exact finite-step identity determines when a joint update increases either teacher's loss. In a three-context example, both updates correct the same source error. The weight update breaks one of two correct target answers. The prompt update can break neither or both. We propose measuring regressions at matched acquisition and reporting unreachable gains. Whether shared prompts reduce interference in trained language models remains open.
\end{minipage}
\end{center}

\section{Introduction}
Suppose a language model learns arithmetic from one teacher and command execution from another. Updating all weights corrects many arithmetic errors but breaks some previously correct commands. A soft prompt breaks fewer commands. Did the prompt preserve a skill, or did it simply learn less arithmetic?

On-policy distillation queries teachers on prefixes generated by the student~\cite{gkd}. These teachers may be domain specialists~\cite{mopd} or checkpoints from one training run~\cite{agent}. We study a single soft prompt that all teachers update jointly and that the student keeps for every task. CSPD~\cite{cspd} composes independently distilled prompts. PromptSD~\cite{promptsd} uses task-specific prompts on the teacher side. Zhu et al.~\cite{grad} trace how teacher gradients translate into optimizer updates and task performance. We ask what changing the trainable parameter block alone can explain when the student, prefixes and teacher scores are held fixed.

We separate three questions that arise at different stages of an update.
\begin{enumerate}
\item \textbf{Does learning from one teacher help the other?} Theorem 1 characterizes exactly when prompt and weight updates always agree on the sign of local transfer. A rank-one prompt can favor either the correction teachers share or the directions in which they disagree.
\item \textbf{What does joint training reveal?} Theorem 2 varies teacher disagreement while preserving the entire pooled training path under the same randomness. The sign of pairwise transfer can flip along this family. Proposition 2 gives an exact test for harm from a finite joint step.
\item \textbf{Which correct answers survive?} Proposition 3 reverses the retention ordering at identical source gain. This motivates a paired test that counts newly solved and newly broken items separately and records failures to reach the target gain.
\end{enumerate}

A prompt can reduce interference if its update preserves a shared correction while suppressing competing corrections. Whether that advantage extends to decoded answers depends on how far the predictions move relative to the decision boundaries of previously solved items.

\clearpage
\section{Training one shared prompt with MOPD}\label{sec:method}
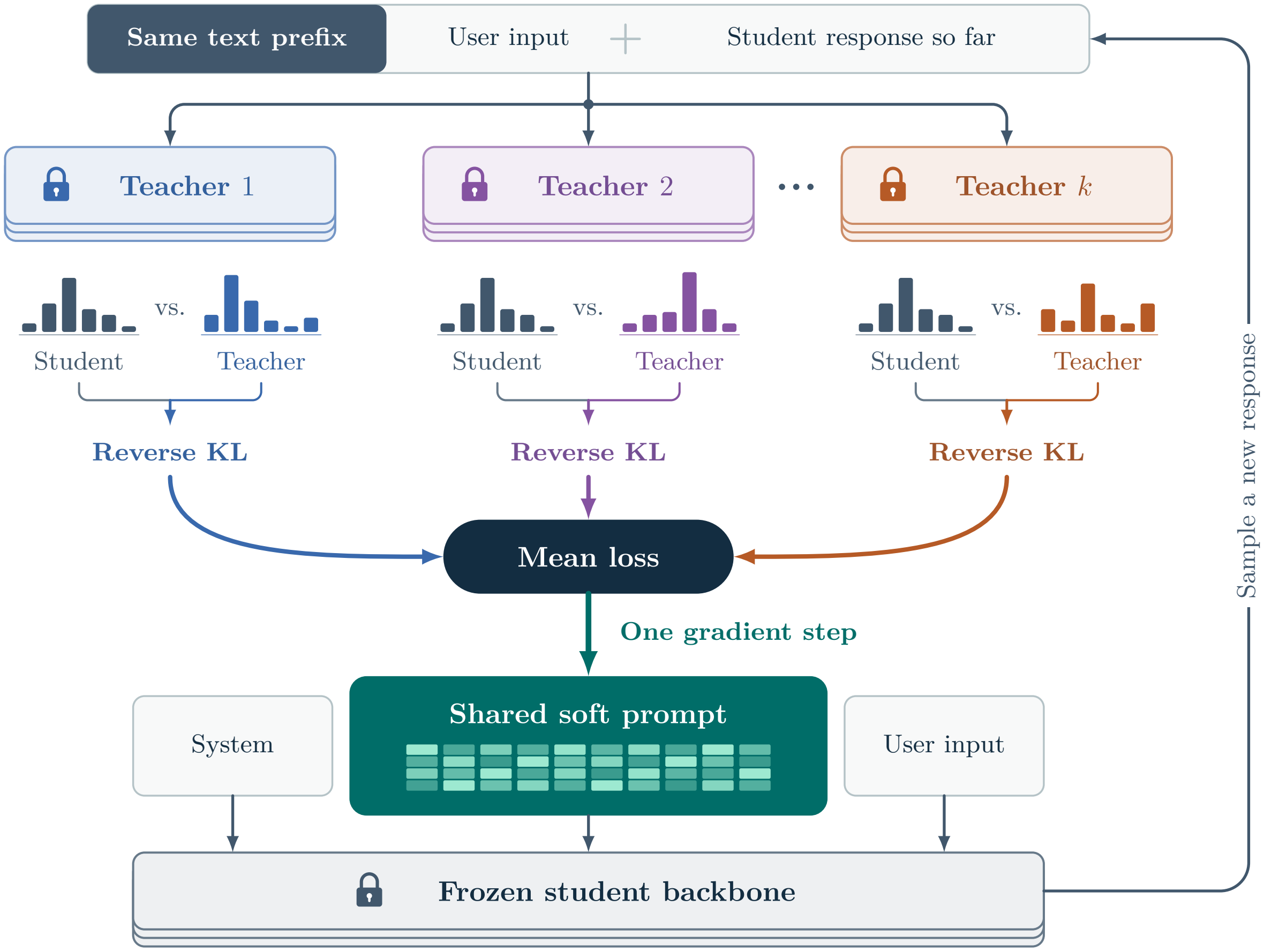
\begin{figure}[ht]
\centering
\definecolor{blueT}{HTML}{3969AD}
\definecolor{plumT}{HTML}{8553A1}
\definecolor{goldT}{HTML}{B65A26}
\definecolor{slateS}{HTML}{41576C}
\definecolor{mintP}{HTML}{A5F0D6}
\begin{tikzpicture}[
  x=1pt,y=-1pt,>=latex,line cap=round,line join=round,
  every node/.style={font=\small,text=ink,inner sep=0pt,outer sep=0pt},
  bold/.style={font=\small\bfseries},
  title/.style={font=\normalsize\bfseries},
  pathS/.style={->,draw=slateS,line width=1pt,rounded corners=5pt},
  token/.style={draw=rulegray,fill=ink!3,rounded corners=4pt,line width=.65pt}
]
% A padlock marks a frozen network.
\newcommand{\frozenmark}[3]{%
  \begin{scope}[shift={(#1,#2)}]
    \draw[#3,line width=1.15pt] (-2.8,0)--(-2.8,-2.7)
      arc[start angle=180,end angle=0,radius=2.8pt]--(2.8,0);
    \fill[#3,rounded corners=1pt] (-4.5,-.7) rectangle (4.5,6);
    \fill[white] (0,2.2) circle (.95pt);
    \draw[white,line width=.85pt] (0,2.2)--(0,4);
  \end{scope}}
% All models condition on this text. Only the student receives the soft prompt.
\draw[token] (39,4) rectangle (391,28);
\fill[slateS,rounded corners=4pt] (39,4) rectangle (144,28);
\node[white,bold] at (91.5,16) {Same text prefix};
\node at (187,16) {User input};
\draw[rulegray,line width=.85pt] (228,11)--(228,21) (223,16)--(233,16);
\node at (311,16) {Student response so far};
\draw[pathS] (215,28)--(215,54);
\draw[pathS] (215,39)--(68,39)--(68,54);
\draw[pathS] (215,39)--(362,39)--(362,54);
\fill[slateS] (215,39) circle (1.8pt);
% Each branch compares its own predictions to the same student distribution.
\foreach \cx/\idx/\col/\bars in {
  68/1/blueT/{6,20,11,4,2,5},
  215/2/plumT/{3,6,7,21,8,3},
  362/k/goldT/{8,4,17,6,3,10}}{
  \begin{scope}[shift={(\cx,0)}]
    \foreach \dy in {6,3,0}{
      \draw[draw=\col!70,fill=\col!10,rounded corners=4pt,line width=.75pt]
        (-58,54+\dy) rectangle (58,81+\dy);}
    \frozenmark{-40}{67}{\col}
    \node[title,text=\col!85!ink] at (6,67.5) {Teacher \(\idx\)};
    \draw[slateS!50] (-53,120)--(-11,120);
    \draw[\col!65] (11,120)--(53,120);
    \foreach \v [count=\j from 0] in {3,10,19,8,6,2}
      \fill[slateS,rounded corners=.8pt] (-52+7*\j,119) rectangle ++(5,-\v);
    \foreach \v [count=\j from 0] in \bars
      \fill[\col,rounded corners=.8pt] (12+7*\j,119) rectangle ++(5,-\v);
    \node[text=slateS] at (-32,129) {Student};
    \node[text=\col!85!ink] at (32,129) {Teacher};
    \node[text=slateS] at (0,111) {vs.};
    \draw[slateS!80,rounded corners=3pt,line width=.75pt] (-32,137)--(-32,143)--(0,143);
    \draw[\col,rounded corners=3pt,line width=.75pt] (32,137)--(32,143)--(0,143);
    \draw[->,\col,line width=.95pt] (0,143)--(0,152);
    \node[bold,text=\col!85!ink] at (0,161) {Reverse KL};
  \end{scope}}
\foreach \x in {283,288,293} \fill[slateS] (\x,68) circle (1.1pt);
% Average the losses, not the teacher probability vectors.
\draw[->,blueT,line width=1.55pt] (68,170) .. controls (68,198) and (118,198) .. (164,198);
\draw[->,plumT,line width=1.55pt] (215,170)--(215,185);
\draw[->,goldT,line width=1.55pt] (362,170) .. controls (362,198) and (312,198) .. (266,198);
\fill[ink,rounded corners=13pt] (164,185) rectangle (266,211);
\node[title,white] at (215,198) {Mean loss};
\draw[->,sea,line width=2pt] (215,211)--(215,240);
\node[bold,sea,anchor=west] at (226,225) {One gradient step};
% Exactly one trainable embedding block, shared by every teacher and task.
\draw[token] (55,247) rectangle (125,282);
\node at (90,264.5) {System};
\fill[sea,rounded corners=6pt] (131,240) rectangle (299,289);
\node[title,white] at (215,254) {Shared soft prompt};
\foreach \j/\vec in {0/{95,50,75,40},1/{45,85,60,95},2/{75,35,95,65},
    3/{50,95,45,80},4/{90,65,80,50},5/{55,80,35,95},
    6/{85,40,90,65},7/{45,95,55,35},8/{95,65,45,80},9/{60,35,95,50}}{
  \foreach \shade [count=\r from 0] in \vec
    \fill[mintP!\shade!sea,rounded corners=.55pt]
      (151+13*\j,264+4.2*\r) rectangle ++(11,3.65);}
\draw[token] (305,247) rectangle (375,282);
\node at (340,264.5) {User input};
\foreach \x/\y in {90/282,215/289,340/282}
  \draw[pathS] (\x,\y)--(\x,302);
\foreach \dy in {6,3,0}
  \draw[draw=slateS!80,fill=slateS!9,rounded corners=4pt,line width=.75pt]
    (55,302+\dy) rectangle (375,329+\dy);
\frozenmark{138}{315}{slateS}
\node[title] at (225,315.5) {Frozen student backbone};
% The next training batch uses fresh student rollouts.
\draw[pathS,rounded corners=10pt] (375,315.5)--(447,315.5)--(447,16)--(391,16);
\node[fill=white,inner sep=3pt,rotate=90,text=slateS] at (447,166) {Sample a new response};
\end{tikzpicture}
\caption{\textbf{Many teachers, one shared soft prompt.} Every frozen teacher scores the same text prefixes from a student rollout. The bars illustrate next-token distributions for the student (gray) and each teacher (color). We average the per-teacher reverse KL losses and backpropagate once per batch through the frozen student, updating only the shared prompt.}
\label{fig:architecture}
\end{figure}

Figure~\ref{fig:architecture} traces a single MOPD step. To compare prompt and weight updates under identical supervision, we give two copies of the student the same sampled prefixes and teacher scores.

% The three columns illustrate k frozen teachers. Bar heights are schematic.

\subsection{A common starting policy}
Let \(z_{\theta,P}(h)\in\R^{V}\) be the next-token logits at a text prefix \(h=(x,y_{<t})\), with backbone parameters \(\theta\) and a matrix \(P\in\R^{m\times d}\) of continuous input embeddings. The student distribution is \(p_{\theta,P}(\cdot\mid h)=\sm(z_{\theta,P}(h))\). The same \(P\) precedes each user message after the fixed system instruction. It is part of the causal context and is excluded from the prediction loss. We use one user turn per example. The frozen teachers \(q_i(\cdot\mid h)\) share a vocabulary with the student. They see the same text prefix without the student's learned vectors.

The two main arms start at the identical function \(p_{\theta_0,P_0}\). In arm \(P\), backpropagation passes through the frozen backbone and updates only the \(md\) prompt entries. In arm \(W\), \(P_0\) is held fixed as a tensor independent of the embedding table, and all backbone parameters are trainable. Keeping the same prefix in both arms controls for input length, attention and position indices. An unprompted weight baseline addresses deployment separately. At inference the prompt arm retains its one learned prompt. There is no teacher, task router or second distillation stage at inference.

\subsection{What constitutes the same supervision?}
At a current state, draw inputs \(x_b\) and sample \(y_b\) from the student. Let \(\cB\) contain the resulting prefixes, their weights \(w_h>0\) with \(\sum_h w_h=1\), and all teacher distributions at those prefixes. Repeated prefixes count with multiplicity. For \(B\) responses of generated lengths \(T_b\), set \(w_{bt}=1/(B T_b)\), including the generated stop token when present. Each teacher scores every prefix. For an active parameter block \(u_H\), \(H\in\{P,W\}\), define
\begin{equation}\label{eq:objective}
 L_i(u_H;\cB)=\sum_{h\in\cB}w_h\,\KL\!\left(p_{u_H}(\cdot\mid h)\,\|\,q_i(\cdot\mid h)\right),
 \qquad L=\frac{1}{k}\sum_{i=1}^k L_i .
\end{equation}
We differentiate the full-vocabulary reverse KL at the sampled prefixes. Inputs, sampled tokens, weights and teacher probabilities are fixed for this differentiation. This is the usual semi-gradient convention. A score-function derivative through the sampling distribution would define a different update. Temperatures are one in the analysis. All probabilities are positive. For example, with \(v=\operatorname{vec}(P)\), the SGD version of the shared-prompt update on batch \(\cB_t\) is
\[
 v_{t+1}=v_t-\frac{\eta_t}{k}\sum_{i=1}^k
 \left.\nabla_v L_i(v;\cB_t)\right|_{v=v_t},\qquad \theta_{t+1}=\theta_0 .
\]
Every teacher acts on the same prompt entries. Only one gradient is applied per batch.

\begin{table}[ht]
\centering
\begin{minipage}{0.985\linewidth}
\hrule height .65pt\vspace{4pt}
\textbf{Algorithm 1\quad Shared soft-prompt training and a paired one-step probe}\par
\vspace{3pt}\hrule\vspace{3pt}
\small
\textbf{Inputs.} A student \((\theta_0,P_0)\), \(k\) frozen teachers, an input stream and a prompt optimizer.
\begin{enumerate}[leftmargin=1.65em,label=\arabic*.,itemsep=1.5pt]
\item Freeze \(\theta_0\). For each batch, generate responses with the current prompt \(P\). Cache token IDs, sequence boundaries, response weights and attention masks.
\item Score those exact text prefixes under each teacher without gradient tracking. Accumulate the mean teacher logits in blocks. Keep individual scores for selected diagnostic batches.
\item On a diagnostic batch, copy the same state into prompt and weight branches. Compute each teacher gradient in each branch. Apply single-teacher and pooled candidate updates to separate copies, evaluate them, then discard the copies.
\item Recompute student logits on the sampled prefixes with gradient tracking. Differentiate Eq.~\eqref{eq:objective} only with respect to \(P\). Apply the pooled optimizer step and refresh the rollouts.
\end{enumerate}
\textbf{Output.} A single prompt used on every task with the original backbone.\par
\vspace{4pt}\hrule height .65pt
\end{minipage}
\end{table}

A paired probe can be exactly on policy for both arms because both start at the same function. After their first independent updates the policies generally diverge. Reusing the same future responses would turn at least one branch into replay. We therefore distinguish local paired probes, fixed-data replay and independent on-policy runs throughout. For long runs, the weight arm follows Algorithm 1 with the trainable and frozen blocks exchanged.

\clearpage
\section{When does a change of parameters reverse interference?}\label{sec:transfer}

\subsection{The response to one teacher}
We first hold the student, all teachers and the sampled batch fixed. Stack the student logits across prefixes into \(z\). Let \(J_H=\partial z/\partial u_H\) at this state, \(b_i=\nabla_z L_i\), and \(g_{i,H}=J_H\T b_i\). A controlled step on teacher \(i\) has the form \(\delta u_H=-\eta M_Hg_{i,H}\), where \(M_H\) is a fixed symmetric positive semidefinite matrix shared across teachers in arm \(H\). The primary case is SGD with \(M_H=I\). Define
\begin{equation}\label{eq:gram}
 K_H=J_H M_H J_H\T,\qquad
 A^H_{ij}=b_i\T K_H b_j=g_{i,H}\T M_Hg_{j,H}.
\end{equation}
\(K_H\) is an update kernel in the common output coordinates, related to the neural tangent kernel~\cite{ntk}. Taking inner products between a prompt gradient and a weight gradient would have no such common meaning. A Taylor expansion gives
\begin{equation}\label{eq:step}
 L_j(u_H-\eta M_H g_{i,H})-L_j(u_H)=-\eta A^H_{ij}+O(\eta^2).
\end{equation}
Thus \(A^H_{ij}<0\) means a sufficiently small step for \(i\) increases \(j\)'s loss on this batch. For \(A^H_{ii}>0\), the ratio \(-A^H_{ij}/A^H_{ii}\) is the first-order cost to \(j\) per unit of improvement on \(i\). It is directional. A negative cost denotes transfer. Appendix~\ref{app:steps} gives a finite-step remainder bound and describes how to assay actual optimizer displacements.

For two teachers we also use a symmetric index
\begin{equation}\label{eq:chi}
 \chi_H=\frac{-2 A^H_{12}}{A^H_{11}+A^H_{22}}\in[-1,1].
\end{equation}
This combines the two directional costs with weights proportional to their respective self-improvements. It is invariant to a common positive rescaling of \(M_H\). When the denominator vanishes the index is undefined. We report both diagonal entries, since a normalized score can hide a nearly immobile student. The index is related to gradient diversity~\cite{graddiv} and differs from negative cosine by a factor \(2\sqrt{A^H_{11}A^H_{22}}/(A^H_{11}+A^H_{22})\) when both norms are positive.

\subsection{A comparison that makes no nesting assumption}
Let \(c=(b_1+b_2)/2\) and \(d=(b_1-b_2)/2\). The shared component is the gradient of the equally weighted student objective. The contrast is the change in that gradient when one switches teachers. For each block define their energies
\begin{equation}\label{eq:energy}
 C_H=c\T K_H c,\qquad D_H=d\T K_H d.
\end{equation}

\statement{Proposition 1}{Exact local comparison}
When both denominators are positive,
\begin{equation}\label{eq:order}
 \chi_H=\frac{D_H-C_H}{D_H+C_H},\qquad
 \chi_P<\chi_W \quad\Longleftrightarrow\quad D_P C_W<D_W C_P.
\end{equation}
For either choice of source teacher, the prompt step helps the other teacher to first order and the weight step hurts it to first order exactly when \(D_P<C_P\) and \(D_W>C_W\).

\begin{argument}
Substitute \(b_1=c+d\) and \(b_2=c-d\) in Eq.~\eqref{eq:gram}. Symmetry cancels the cross terms in \(A^H_{12}=C_H-D_H\), while \(A^H_{11}+A^H_{22}=2(C_H+D_H)\). Cross-multiplication gives the strict comparison. The range follows from nonnegativity of both energies.
\end{argument}

A uniform attenuation of both components cannot improve this index. When both shared energies are positive, the prompt has to attenuate the contrast \emph{relative to} the shared component more than the weight update does. The two Jacobians need not have nested column spaces. This matters because a continuous input and an internal weight perturbation need not realize the same changes in output probabilities.

\subsection{No parameterization wins for all teachers}
For each prefix \(h\), write \(p_h=\sm(z_h)\), \(F_h=\diag(p_h)-p_hp_h\T\), and let \(\ell_{i,h}\) be any logits for the teacher. Direct differentiation of reverse KL yields
\begin{equation}\label{eq:grad}
 b_{i,h}=w_h F_h(z_h-\ell_{i,h}).
\end{equation}
Indeed, the derivative with respect to \(p_h\) contains a constant vector, which \(F_h\) annihilates. The same holds for the two softmax normalizers. The admissible output gradients lie in the space \(\cV\) of vectors that sum to zero within each prefix. Here we combine identical prefix contexts and their weights before defining \(\cV\).

\statement{Lemma 1}{Realizability at a fixed policy}
For a finite batch of distinct contexts with positive weights and student probabilities, every \(b\in\cV\) is the reverse-KL gradient of a full-support conditional teacher at that policy.

\begin{argument}
For any vector \(v\), \(v\T F_hv\) is the variance of its entries under \(p_h\). Hence the only null vectors of \(F_h\) are constants. Solve \(F_h a_h=b_h/w_h\) on the zero-sum subspace and set \(q_h=\sm(z_h-a_h)\). Equation~\eqref{eq:grad} gives the claim. Off-batch conditionals can be chosen arbitrarily.
\end{argument}

\statement{Theorem 1}{Sign reversals under matched supervision}
Restrict the quadratic forms of \(K_P,K_W\) to \(\cV\) and assume that neither is identically zero. The signs of \(A^P_{12}\) and \(A^W_{12}\) agree for every full-support teacher pair if and only if the two restricted forms are positive scalar multiples. Otherwise there exist teacher pairs producing strict opposite signs in either ordering, even with the same starting student and the same prefixes.

\begin{argument}
Proportional quadratic forms induce proportional bilinear forms by polarization. For the converse, write \(f_H(v)=v\T K_H v\). The set where both forms are positive is open and dense in \(\cV\), since the null space of each nonzero positive semidefinite form is a proper subspace. If \(f_P/f_W\) were constant on this set, continuity would imply proportionality everywhere. Otherwise choose \(a,b\) in the set such that \(f_P(a)/f_W(a)>f_P(b)/f_W(b)\). Then a scalar \(t>0\) exists with
\[
 \frac{f_W(a)}{f_W(b)}<t^2<\frac{f_P(a)}{f_P(b)} .
\]
Take \(c=a\), \(d=tb\). Lemma 1 realizes \(c+d\) and \(c-d\) as the two teacher gradients. Now \(C_P>D_P\) and \(C_W<D_W\). Interchanging \(c\) and \(d\) reverses both strict inequalities. Scaling both by any common positive number preserves the signs and can place the teachers arbitrarily close to the initial policy on this batch.
\end{argument}

The theorem concerns possible conditional teachers. A particular training trajectory can occupy a much smaller set. It makes no frequency claim about real checkpoints. A positive scalar rescaling of learning rate cannot change the sign, but a coordinate-wise preconditioner can. We therefore make the optimizer part of the comparison.

\section{What joint MOPD training can conceal}\label{sec:mixtures}
The previous section changes the student update while holding the teachers fixed. We now hold an update rule fixed and change the teachers. This gives a control for the interpretation of any claimed conflict diagnostic.

\subsection{Equal pooled updates with unequal transfer}
For fixed functions \(a_h\) and \(r_h\) of every possible text prefix, define two teachers
\begin{equation}\label{eq:family}
 q_{+,h}^{\lambda}=\sm(a_h+\lambda r_h),\qquad
 q_{-,h}^{\lambda}=\sm(a_h-\lambda r_h),\qquad \lambda\geq 0.
\end{equation}
Let \(q_{0,h}=\sm(a_h)\) and \(L_0\) denote its reverse-KL loss. The original pair of positive teachers is represented at \(\lambda=1\) by taking \(a_h\) and \(r_h\) to be the half-sum and half-difference of their log probabilities. The family varies disagreement at fixed mean logits. The geometric aggregation of reverse KL is known~\cite{dist}. Its consequence here concerns the information lost in the pooled update.

\statement{Theorem 2}{Training-path invariance and a transfer threshold}
Assume uniform teacher weights, fixed teacher functions of the prefix and differentiating only through the student distribution at a sampled prefix. Suppose sampling, optimizer state and stopping depend on the student, the pooled gradient, exogenous schedules and shared randomness only. Within a given arm, every \(\lambda\) in Eq.~\eqref{eq:family} then produces the same sequence of student parameters and sampled tokens in exact arithmetic. At any shared state, define \(C_H,D_H\) using \(\lambda=1\). The cross-teacher inner product is
\begin{equation}\label{eq:threshold}
 A^H_{+-}(\lambda)= C_H-\lambda^2 D_H .
\end{equation}
If both energies are positive, the sign changes at \(\lambda_H^\star=\sqrt{C_H/D_H}\). The training trajectory alone therefore cannot determine even the sign of the single-teacher transfer at that state.

\begin{argument}
Write \(s(v)=\log\sum_j \exp(v_j)\). On every fixed batch the pooled loss is
\begin{equation}\label{eq:offset}
 \frac{L_+^\lambda+L_-^\lambda}{2}=L_0+
 \sum_h w_h\left[\frac{s(a_h+\lambda r_h)+s(a_h-\lambda r_h)}{2}-s(a_h)\right].
\end{equation}
The bracket is independent of the student parameters conditional on the batch. Starting from identical state and randomness gives identical responses and identical pooled gradients. The next optimizer and student states coincide, so induction proves the path statement. By Eq.~\eqref{eq:grad}, the individual output gradients at each state are \(c+\lambda d\) and \(c-\lambda d\), with \(d_h=-w_hF_h r_h\). Substitution gives Eq.~\eqref{eq:threshold}.
\end{argument}

The pooled \emph{loss values} can change with \(\lambda\). Training that adapts to those values, clips gradients separately by teacher, routes using teacher confidence, or optimizes a derivative through prefix sampling need not be invariant. The trajectory result compares values of \(\lambda\) \emph{within} each arm. Prompt and weight arms generally follow different paths.

\subsection{A two-prefix counterexample}
Consider two equally weighted Bernoulli next-token predictions, parameterized by their scalar log odds. At \(z=(0,0)\) each probability is \(1/2\). Choose \(a=(-2,0)\) and \(r=(0,-2)\). Since the derivative of each weighted reverse KL is \((z_h-\ell_h)/8\) at the origin, \(c=(1,0)/4\) and \(d=(0,1)/4\) at \(\lambda=1\). The weight arm controls both logits independently. A scalar prompt \(s\) controls them as \(z=(s,\rho s)\). With plain SGD,
\begin{equation}\label{eq:toy}
 K_W=I_2,\qquad K_{P,\rho}=(1,\rho)\T(1,\rho),\qquad
 \chi_{P,\rho}(\lambda)=\frac{\rho^2\lambda^2-1}{\rho^2\lambda^2+1}.
\end{equation}
All arms have \(C_H=1/16\). At \(\lambda=1\), the two scalar prompts with \(\rho=1/2\) and \(\rho=2\) have opposite transfer signs despite identical trainable dimension and identical first-order pooled progress. The weight arm is neutral. This is a local model of two response directions, without any assumption that a particular transformer realizes them.

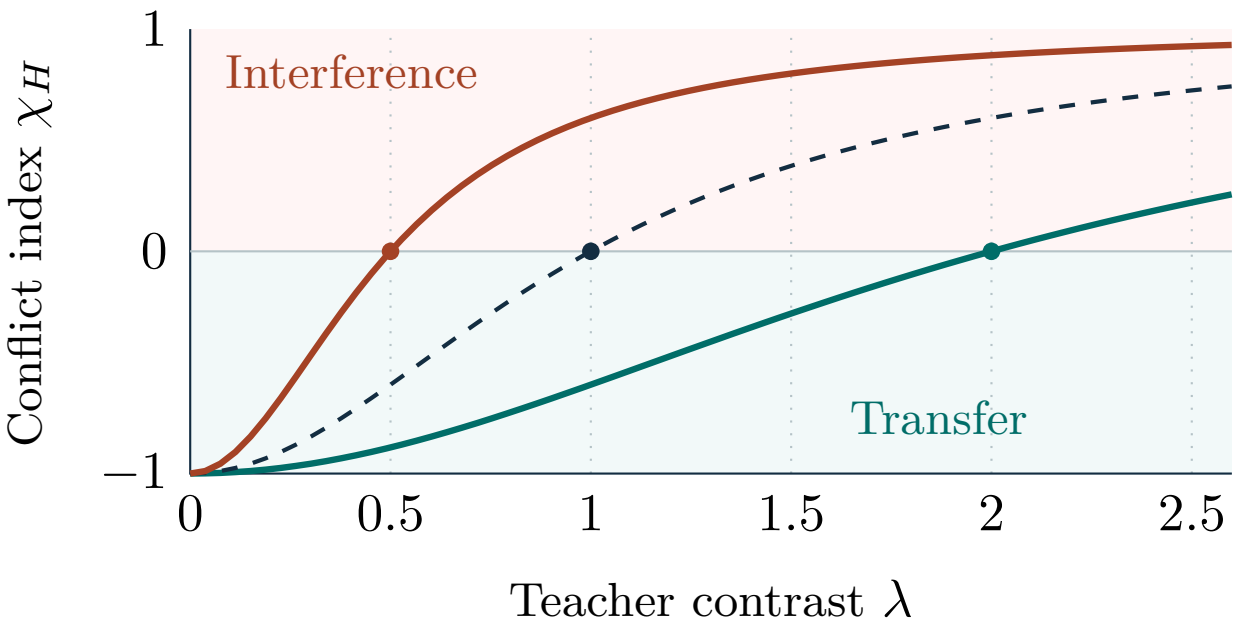
\begin{figure}[ht]
\centering
\begin{minipage}[c]{.60\linewidth}
\centering
\begin{tikzpicture}[x=2.65cm,y=1.47cm,every node/.style={font=\small}]
\fill[red!4] (0,0) rectangle (2.60,1);
\fill[teal!5] (0,0) rectangle (2.60,-1);
\foreach \x in {0.5,1,1.5,2,2.5} {
  \draw[rulegray,thin,dotted] (\x,-1)--(\x,1);
  \node[below] at (\x,-1.02) {\(\x\)};
}
\foreach \y in {-1,0,1} {\node[left] at (-.01,\y) {\(\y\)};}
\draw[ink,thin] (0,1)--(0,-1)--(2.60,-1);
\draw[rulegray] (0,0)--(2.60,0);
\node[below] at (0,-1.02) {\(0\)};
\node[above right,rust] at (.04,.65) {Interference};
\node[below right,sea] at (1.60,-.59) {Transfer};
\draw[sea,very thick,domain=0:2.60,samples=70] plot (\x,{(.25*\x*\x-1)/(.25*\x*\x+1)});
\draw[ink,thick,dashed,domain=0:2.60,samples=70] plot (\x,{(\x*\x-1)/(\x*\x+1)});
\draw[rust,very thick,domain=0:2.60,samples=70] plot (\x,{(4*\x*\x-1)/(4*\x*\x+1)});
\foreach \x/\col in {.5/rust,1/ink,2/sea} {\fill[\col] (\x,0) circle (1.65pt);}
\node at (1.30,-1.56) {Teacher contrast \(\lambda\)};
\node[rotate=90] at (-.40,0) {Conflict index \(\chi_H\)};
\end{tikzpicture}
\end{minipage}\hfill
\begin{minipage}[c]{.385\linewidth}
\centering\small
\setlength{\tabcolsep}{4pt}
\begin{tabular}{@{}lrr@{}}
\toprule
Update & \(\lambda^\star\) & \(\chi_H(1)\)\\
\midrule
\textcolor{rust}{Prompt \(\rho=2\)} & \(1/2\) & \(+0.60\)\\
\textcolor{ink}{Weights} & \(1\) & \(0\)\\
\textcolor{sea}{Prompt \(\rho=1/2\)} & \(2\) & \(-0.60\)\\
\bottomrule
\end{tabular}\par\smallskip
\raggedright Both prompts have one trainable scalar. Only the relative response of the second logit changes.
\end{minipage}
\caption{\textbf{The same parameter count permits opposite transfer signs.} Exact curves from Eq.~\eqref{eq:toy}. Dots mark the sign changes. The dashed line is the two-weight model. Within each arm, varying \(\lambda\) leaves the pooled semi-gradient unchanged. These are analytical values, with no fitted model or benchmark measurements.}
\label{fig:contrast}
\end{figure}

\subsection{An exact test for a finite pooled step}
Pairwise transfer asks what happens if one teacher acts alone. The joint step can behave differently. For any two student predictions \(p,p'\) on the same batch, let \(\Delta L_i=L_i(p')-L_i(p)\) and \(B_r=\sum_h w_h\inner{p'_h-p_h}{r_h}\).

\statement{Proposition 2}{Worst-teacher change}
For the pair in Eq.~\eqref{eq:family}, with any optimizer and a finite displacement,
\begin{equation}\label{eq:finite}
 \Delta L_\pm^\lambda=\Delta L_0\mp\lambda B_r,\qquad
 \max\{\Delta L_+^\lambda,\Delta L_-^\lambda\}=\Delta L_0+\lambda|B_r|.
\end{equation}
Both losses are nonincreasing exactly when \(-\Delta L_0\geq\lambda|B_r|\).
\begin{argument}
In \(L_\pm^\lambda-L_0\), the student entropy cancels. The normalizers are constants on each prefix and cancel when taking the difference from \(p\) to \(p'\). What remains is \(\mp\lambda B_r\). Taking the larger of the two changes gives the identity.
\end{argument}

For a joint preconditioned gradient step, the right side of Eq.~\eqref{eq:finite} equals
\(\eta(-C_H+\lambda|c\T K_Hd|)+O(\eta^2)\).
Cauchy--Schwarz gives \(|c\T K_Hd|\leq\sqrt{C_HD_H}\). Thus positive pairwise transfer is sufficient for strict improvement of both losses to first order when \(C_H>0\). Negative pairwise transfer alone does not imply joint harm. With \(K_W=I_2\) in Eq.~\eqref{eq:toy}, the cross term vanishes even for \(\lambda>1\). Both losses improve under a small pooled step while the two single-teacher steps oppose one another. All statements in this section concern losses on fixed prefixes. Correctness after free decoding is a separate outcome.

\section{A behavioral reversal at equal source gain}\label{sec:behavior}
A sign reversal for an infinitesimal loss need not change a single decoded token. We next construct a finite update in which the two parameterizations learn the same source example, yet one loses more target examples. The ordering can reverse while the initial predictions and both teachers stay fixed.

\statement{Proposition 3}{Equal acquisition, either retention ordering}
There is a three-context binary prediction problem on which one pooled MOPD step gives identical source gains in a one-parameter prompt arm and a three-parameter weight arm. The weight arm loses half of its initially correct target examples. The prompt arm can lose none or all of them, depending only on its response direction.

\begin{argument}
The first context is a source item with label 1. The other two have label 0. Each response consists of one token, so sampling the first prediction visits exactly the same three prefixes in every arm. Give each context weight \(1/3\). Let \(s\) be a scalar prompt coordinate and \(u,v,w\) the weight coordinates, all initially zero. The three log odds for label 1 are
\[
 z(s,u,v,w)=
 \left(-\tfrac12+u+s,\quad -\tfrac34+u+v+\rho s,\quad
             -\tfrac32+u+w+\rho s\right).
\]
Use greedy decoding. The source answer is initially incorrect and both target answers are correct. Define two fixed teachers with log odds \(a+r\) and \(a-r\), where
\[
 a=(\tfrac12,-\tfrac34,-\tfrac32),\qquad r=(1,\tfrac12,\tfrac12).
\]
They differ on all three contexts. By Eq.~\eqref{eq:offset}, the pooled output gradient depends only on \(a\). With \(\sigma\) the logistic function and \(f=\sigma(-1/2)(1-\sigma(-1/2))>0\), that gradient is \((-f/3,0,0)\). A plain SGD step of size \(3/f\) sets \(s=1\) in the prompt arm or \(u=1,\ v=w=0\) in the weight arm. The source log odds become \(1/2\) in every case. The target logits depend on how far the update moves the other contexts.
\begin{center}
\begin{tabular}{@{}lccc@{}}
\toprule
Trainable block & Source log odds & Target log odds & Correct targets lost\\
\midrule
Prompt, \(\rho=1/2\) & \(1/2\) & \((-1/4,-1)\) & \(0/2\)\\
Weights & \(1/2\) & \((1/4,-1/2)\) & \(1/2\)\\
Prompt, \(\rho=2\) & \(1/2\) & \((5/4,1/2)\) & \(2/2\)\\
\bottomrule
\end{tabular}
\end{center}
All values follow by substitution. No target logit is tied. Both the source correctness gain and the change in the full source distribution agree exactly across arms.
\end{argument}

This example isolates spillover to other inputs. The pooled target gradient is initially zero, yet the source update can cross target decision boundaries. Taking \(r\) arbitrarily close to zero leaves this behavior unchanged while both teacher gradients become aligned. Even weak pairwise conflict can therefore accompany severe behavioral interference. Appendix~\ref{app:margin} gives a sufficient retention condition on the original greedy prefixes for a vocabulary of any size.

The construction uses unrestricted local response directions in a binary model. It excludes a dimension-only guarantee. Whether pretrained language models favor the benign direction is an empirical question about their Jacobians, their teachers and the margins of previously solved examples.

\section{Testing retention at matched acquisition}\label{sec:protocol}
Proposition 3 holds the source gain fixed and counts the correct answers lost elsewhere. The same distinction matters for joint learning. A lower regression rate is hard to interpret if the prompt also acquires fewer skills. We propose a paired test for two tasks. Appendix~\ref{app:protocol} specifies a possible implementation. All settings are prospective.

\subsection{Separating acquisition from regression}
Let \(S_0\) be the common initial student. For task \(j\), a fixed set \(E_j\) and greedy decoding, let \(a_j(S;x)\) denote binary correctness. Partition \(E_j\) into \(U_j\), initially incorrect items, and \(V_j\), initially correct items. Define acquisition \(G_j\) and regression \(R_j\) by
\begin{equation}\label{eq:gain}
 G_j(S)=\frac{\sum_{x\in U_j}a_j(S;x)}{|U_j|},\qquad
 R_j(S)=\frac{\sum_{x\in V_j}[1-a_j(S;x)]}{|V_j|}.
\end{equation}
A zero denominator is undefined. These sets remain fixed within a pair. Net accuracy change is \((|U_j|G_j-|V_j|R_j)/|E_j|\). Matching newly solved items separately avoids using the very regressions being tested to define equal learning. Denote the two-task means by \(\bar G\) and \(\bar R\).

\head{Paired intervention}
Sample responses to one balanced set of inputs using \(S_0\). Both teachers score every sampled prefix. Starting from two copies of \(S_0\), compute a pooled SGD direction for the prompt in one copy and for the weights in the other. Vary only step size along each direction. This keeps the supervision identical across all candidate steps.

\head{Matching without looking at regressions}
Fix a target mean acquisition \(\gamma\) in advance. On calibration items, find the first adjacent steps that bracket it, starting from zero. If their gains satisfy \(g_-<\gamma\leq g_+\), choose the upper model with probability \(\alpha=(\gamma-g_-)/(g_+-g_-)\) and the lower model otherwise. This policy selects one whole model per query and attains \(\gamma\) in expectation on calibration data. Freeze the probabilities before evaluating either model on blind test items.

\head{Blind comparison}
For each arm \(H\), let \(S_H(\gamma)\) denote this policy. Compute its expected test scores by weighting the two deterministic models' scores. The primary contrast is
\begin{equation}\label{eq:estimand}
 \Delta_R(\gamma)=\bar R(S_P(\gamma))-\bar R(S_W(\gamma)).
\end{equation}
A negative value favors prompts. Check that acquisition is equivalent on each test task and report both task regressions. If either arm misses the target, report the failed match. The comparison among successful pairs is conditional on joint reachability. Appendix~\ref{app:protocol} gives the decision rule and bounds for missing pairs.

\subsection{What the comparison can establish}
Only the initial step can guarantee identical supervision while both arms sample on policy. Table~\ref{tab:levels} distinguishes this local question from the effects of repeated updates and changing rollouts.
\begin{table}[ht]
\centering\small
\begin{tabularx}{\linewidth}{@{}>{\raggedright\arraybackslash}p{.18\linewidth}Y Y@{}}
\toprule
Comparison & Shared across arms & What it identifies\\
\midrule
One-step probe & Student function, sampled tokens, teacher scores, token weights, optimizer rule & Local effect of changing which block is trainable on the same supervision.\\
Fixed replay & Prefixes sampled once from \(S_0\) and the teachers' scores on those prefixes & Cumulative parameterization effect on identical data, off policy after divergence.\\
On-policy run & Initial state, task stream, sampling rule, teacher pool, loss and budget & Effect of a training choice, including changes in the responses that each student visits.\\
\bottomrule
\end{tabularx}
\caption{\textbf{Matching supervision over time.} Only the first comparison simultaneously ensures identical visited prefixes and on-policy sampling in both arms.}
\label{tab:levels}
\end{table}

\section{Related work}
\head{Where the prompt enters distillation}
A soft prompt can represent a specialist, supply privileged information to a teacher, or store what a student learns from several teachers. These choices determine which parameters receive gradients and which context is available at inference. Table~\ref{tab:prior} compares the interventions most closely related to ours.

\begin{table}[ht]
\centering\small
\begin{tabularx}{\linewidth}{@{}>{\raggedright\arraybackslash}p{.21\linewidth}Y Y@{}}
\toprule
Study & How teachers affect the student & Question addressed\\
\midrule
CSPD~\cite{cspd} & Each expert is distilled into a separate prompt on a frozen backbone. The prompts are concatenated at inference. & How well do independently trained prompts compose as new experts become available?\\
\addlinespace[3pt]
PromptSD~\cite{promptsd} & A task-specific prompt conditions the teacher for each example. The student learns without these prompts. & Can privileged teacher context transfer several tasks to a student that runs without prompts?\\
\addlinespace[3pt]
From Gradients to Capabilities~\cite{grad} & Multiple specialists supervise a student. The study tracks teacher gradients, optimizer updates and task performance. & How do individual teacher signals translate into parameter changes and learning curves in practice?\\
\addlinespace[3pt]
\textbf{This work} & Every teacher scores the same prefixes. All gradients update one shared student prompt, retained at inference. & When can switching from weights to a prompt reverse transfer or change retention at equal gain?\\
\bottomrule
\end{tabularx}
\caption{\textbf{The role of the trainable block.} Our paired comparison starts with identical student predictions, including the same initial prompt in the weight control.}
\label{tab:prior}
\end{table}

\head{Teacher selection and parameter constraints}
Specialist ensembles~\cite{mopd}, checkpoint selection~\cite{agent}, verifier gates~\cite{vg} and multimodal consensus~\cite{cp} change the supervision available on a rollout. We fix teacher scores and weights in each paired probe. Prompt tuning~\cite{lester}, multitask prompt transfer~\cite{multi} and low-rank adaptation~\cite{lora} constrain different parameters. The expressivity of input-side changes has architectural limits~\cite{petrov}. Multi-teacher prompt distillation has also been studied for CLIP classifiers~\cite{prof}.

\head{What pooled gradients reveal}
Multitask studies analyze gradient conflict~\cite{pcgrad}, diversity~\cite{graddiv} and the effect of one task's update on another~\cite{tag}. MOPD analyses connect distillation to Fisher merging~\cite{fisher} and project optimizer displacements~\cite{up}. Reverse-KL aggregation into a geometric mean is known~\cite{dist}. Theorem 2 uses that identity to keep the entire pooled training path fixed while changing the sign of pairwise transfer. Proposition 2 separately characterizes the worst teacher loss change for a finite step.

\section{Limitations and conclusion}
The proofs assume positive probabilities on a common finite vocabulary and fixed prefix weights during differentiation. Teacher-dependent routing can break path invariance. Clipping, rounding and optimizer history can alter the local comparison. Theorem 1 ranges over possible conditional teachers and gives no estimate of sign reversals among trained checkpoints. The tasks in Appendix~\ref{app:protocol} cover only a narrow range of verifiable behavior.

One shared prompt can either increase or decrease interference. Its response to disagreement relative to the shared correction determines local transfer. Even favorable transfer can coexist with losses on previously solved items. Evidence of a behavioral benefit would require fewer held-out regressions at comparable acquisition, together with the fraction of runs in which both arms reached that gain.

\head{Use of generative AI}
OpenAI Codex assisted with the literature search, development and checking of mathematical arguments, manuscript drafting and \LaTeX{} preparation. The numerical examples in this article are analytical constructions. No language-model training results are presented.

\clearpage\appendix
\section{Practical diagnostics for the local comparison}\label{app:steps}
\subsection{A finite radius for a sign prediction}
Fix a branch and write \(v=M_Hg_{i,H}\). If \(\nabla L_j\) is \(\beta_j\)-Lipschitz along the step segment, integration along the line gives
\begin{equation}\label{eq:bound}
 \left|L_j(u_H-\eta v)-L_j(u_H)+\eta A^H_{ij}\right|
 \leq \tfrac12\beta_j\eta^2\norm{v}^2 .
\end{equation}
Indeed, integrate the inner product of \(v\) with the difference between the gradient at the start and the gradient at \(u_H-tv\), for \(t\) from \(0\) to \(\eta\). The integrand is bounded in absolute value by \(\beta_j t\norm v^2\). For a nonzero cross term and positive curvature bound, the predicted sign is correct whenever \(0<\eta<2|A^H_{ij}|/(\beta_j\norm{v}^2)\). This is a sufficient condition. The protocol measures the actual changes instead of assuming that the bound holds.

If the optimizer produces \(\delta u_H\) with momentum, weight decay, clipping or coordinate-wise scaling, the direct first-order quantity is \(g_{j,H}\T\delta u_H\). A positive value predicts harm. The same bound applies with \(\eta v\) replaced by \(-\delta u_H\). To isolate the effect of teacher \(i\) under nonzero optimizer history, fork the optimizer twice and compare its actual displacement with the displacement under a zero gradient tensor, keeping all other state fixed. Log both the total and the incremental change. A missing gradient can skip an update in some implementations, so it does not implement this control. Theorem 1 assumes a fixed preconditioner.

\subsection{More than two teachers}
Let \(v_i=M_H^{1/2}g_{i,H}\), \(\bar v=k^{-1}\sum_i v_i\), \(C=\norm{\bar v}^2\) and \(D=k^{-1}\sum_i\norm{v_i-\bar v}^2\). Expanding the squared norm of \(\sum_i v_i\) gives
\[
 \frac{1}{k(k-1)}\sum_{i\ne j}v_i\T v_j=C-\frac{D}{k-1},\qquad
 \frac1k\sum_i\norm{v_i}^2=C+D .
\]
Dividing the negative of the first average by the second recovers Eq.~\eqref{eq:chi} for \(k=2\). An average can conceal a harmful pair. Report the whole pair matrix and the worst held-out regression alongside it. Computing the Gram matrix requires vector products of gradients and never requires an explicit output Jacobian.

A finite-step extension also follows directly. For fixed teacher logits \(\ell_{i,h}\) and weights \(\alpha_i\geq0\) summing to one, define \(a_h=\sum_i\alpha_i\ell_{i,h}\) and \(r_{i,h}=\ell_{i,h}-a_h\). Let \(L_0\) correspond to \(\sm(a_h)\). Then
\[
 \max_i\Delta L_i=\Delta L_0-\min_i\sum_h w_h\inner{p'_h-p_h}{r_{i,h}} .
\]
This follows by canceling the two student entropy terms for each teacher separately. It requires no common parameterization and holds for any two predictive distributions on the same prefixes.

\section{A retention check for greedy decoding}\label{app:margin}
Let \(p\) be the initial next-token distribution at an original greedy prefix and \(p'\) the updated one. Assume \(p\) has unique largest probability \(u\) and runner-up probability \(v>0\). Define
\begin{equation}\label{eq:margin}
 m(p)=u\log\frac{2u}{u+v}+v\log\frac{2v}{u+v}.
\end{equation}
If \(\KL(p\|p')<m(p)\), the greedy token must remain unchanged.

\begin{argument}
Fix any rival with original mass \(b\leq v\). Minimize \(\KL(p\|q)\) over distributions where the rival ties or exceeds the original winner. The unconstrained optimum \(p\) violates this inequality. Convexity forces the constrained minimum onto the tie boundary. With the two entries tied, maximization of \(\sum_i p_i\log q_i\) under normalization gives mass \((u+b)/2\) on each and leaves every other entry unchanged. The minimum is Eq.~\eqref{eq:margin} with \(b\) in place of \(v\). Its derivative in \(b\) is \(\log(2b/(u+b))<0\), so the runner-up is the least costly rival.
\end{argument}

Check every position of a correct greedy response, including its stop token. Passing everywhere preserves the response by induction. Thus the fraction of correct items with an initial tie or a failed check upper-bounds regression. Different answers can both be correct, so report actual regressions too.

\section{Implementation of the proposed paired test}\label{app:protocol}
The following choices specify a prospective test of Section~\ref{sec:protocol}.

\subsection{Teacher construction and data separation}
The primary specification uses \href{https://huggingface.co/Qwen/Qwen3-1.7B}{Qwen3-1.7B}~\cite{qwen} with thinking mode disabled. The two skills are numerical word-problem solving on \href{https://github.com/openai/grade-school-math}{GSM8K}~\cite{gsm} and compositional command execution on the \href{https://github.com/brendenlake/SCAN}{SCAN simple split}~\cite{scan}. Both tasks have executable answer checks. They differ in output length, target syntax and pretraining exposure, so results must be reported separately by direction.

For each task allocate 2,048 training inputs to specialist fitting, 2,048 to distillation, 512 to optimizer selection, 512 to gain calibration and 512 to independent diagnostics. Use only official training data. Group duplicates, exclude test overlaps and reserve tests for final evaluation. If a partition falls short, shrink all training partitions in that domain proportionally before fitting. Publish split manifests, data revisions and excluded counts. Pretraining overlap cannot be excluded by these splits.

Train one specialist per task from the same unprompted backbone by supervised next-token learning on that task's fitting partition. Use a fixed final teacher after one epoch. Verify the two in-domain advantages on the diagnostic split and report the full two-by-two accuracy matrix. Retain weak pairs in the primary analysis. A weak teacher and a harmful update are different explanations. As a separate replication, save a single mixed-task trajectory before, between and after two domain blocks, reverse their order in a second run, and use the two post-block checkpoints as teachers. This tests temporal complementarity without selecting checkpoints on test performance.

\subsection{Inputs, scoring and initial states}
Use seeds 101 through 108. Normalize input whitespace for duplicate checks and grouping, retain raw text for inference and group any exact or near-duplicate variants before assignment. Within each official training split, permute groups once with seed 101, then allocate them in the order listed above. Never split a group to fill a quota. The remaining examples are unused. Archive immutable example identifiers and the tokenizer revision. Use the same fixed split in every training seed.

For GSM8K, ask for a worked solution ending with a separate line containing four hash signs followed by a number. Preserve the reference final-answer delimiter and remove calculator annotations from training text. Strip comma group separators, parse a single signed integer or finite decimal after the final delimiter and compare exact rational values with the reference. For SCAN, ask for the action sequence as space-separated dataset symbols in execution order. After trimming whitespace, compare the complete case-sensitive token list. Use greedy decoding with a maximum of 512 generated tokens on both tasks. Treat invalid formats, missing answers and truncations as incorrect. Preserve all items in the denominator.

Initialize \(P_0\) from a seeded sample of 64 ordinary input embedding rows, excluding special tokens. Detach and copy the rows. Insert them between the system and user segments with contiguous positions and the usual causal mask. Disable dropout and cache reuse across different prompts. Check the two initial student distributions before any update. For other prompt lengths, take nested prefixes of a single seeded draw of 256 rows. Rebuild the frozen-prefix control at every length.

\subsection{Primary step and acquisition matching}
Sample two responses from \(S_0\) per distillation input on a batch of 256 inputs per task. Use Eq.~\eqref{eq:objective} with both teachers. Apply plain SGD to either 64 prompt vectors or all weights with the same 64 vectors frozen. Fix \(\gamma=0.02\) before calibration.

\head{Matched movement}
Target mean old-to-new student KL values of \(10^{-5},10^{-4},10^{-3},10^{-2},10^{-1}\) nats per generated token on a fixed batch of original calibration prefixes. Double a small step size until each target is bracketed, then bisect up to 20 times. Require relative error below 10\%. Flag flat directions, non-finite values, nonmonotonicity and failed brackets. Use the contiguous successful grid from zero. Match acquisition separately.

\clearpage
\head{Decision rule}
Report the two enclosing deterministic states and their mixing probabilities for each matched arm. A claim of lower mean regression at comparable acquisition requires the paired 95\% interval for \(\Delta_R\) to lie below zero and a two-sided 90\% interval for each task's blind acquisition gap to lie inside \([-0.01,0.01]\). This checks equivalence within one percentage point per task. Also report the worse task regression in each arm.

\head{Unattainable gains}
An arm that never reaches \(\gamma\) has no valid matched observation. Report joint reachability, separate denominators and the common range of gains. The complete-pair estimate is conditional on reachability. If a fraction \(u\) of equally weighted pairs is missing, include the range \((1-u)\overline\Delta_{\rm obs}\pm u\) for any bounded completion, since each missing difference lies in \([-1,1]\). With no complete pair the range is \([-1,1]\). We make no unconditional superiority claim from a selected subset.

\subsection{Diagnostic branches and longer runs}
\head{Local probes}
At initialization and after 16, 64 and 128 pooled updates of each reference run, fork the current \((\theta,P)\) twice. In one copy update the prompt and in the other update the backbone. Both copies inherit exactly the same current tensors, even when the reference previously trained the other block. Reset probe optimizer state. For each of 16 fresh balanced diagnostic batches compute \(A^H_{ij}\), \(\chi_H\), \(C_H\), \(D_H\), the two directional costs and the worst finite loss change. Store signs before aggregating. Verify the base logits, masks and input identities before each comparison. Use the same sampled batch for the analytical check and a disjoint set of prefixes for out-of-sample loss. Discard the branches. These are repeated measurements within a run.

\head{Single-teacher branches}
Repeat the same assay using only \(L_i\) on the same input mixture. Match \(G_i\) and measure \(R_j\) for \(i\ne j\). Report both directions. This tests whether learning from a particular teacher hurts the other task. A change in the joint result alone cannot identify its source.

\head{Longer training}
Run fixed replay and fresh on-policy sampling separately for 128 pooled updates. Match total exposure in replay by varying the learning rate at fixed horizon. In fresh runs, save complete learning curves and compare common acquisition levels across checkpoints. Report task-wise gains, regressions, costs and unreachable targets. An improvement confined to replay supports a fixed-data claim. Only an advantage in fresh runs supports sustained on-policy benefit.

\subsection{Controls and inference}
Additional controls include an unprompted full model, a low-rank weight update~\cite{lora}, a parameter-count-matched random coordinate subset of the backbone, and separate prompts distilled independently and concatenated at inference~\cite{cspd}. Compare the latter both at matched total prefix length and at matched per-teacher length. Include joint offline prompt fitting to filtered teacher responses to test the importance of on-policy sampling~\cite{vs}. Extra controls change aspects of the objective or context and remain outside the primary contrast.

Use eight independent paired seeds, regenerating specialist fits, initial prompts and sampling streams. For each seed, keep examples, teacher identities and random-number streams paired wherever the design allows. Estimate uncertainty with 10,000 paired bootstrap replicates over seeds and test input groups, drawing each group's indices once per replicate for all arms. Resample calibration groups separately and recompute bracketing for every replicate. Report failed matches. Show per-seed values, paired sign reversals and both denominators. Treat the two task domains as fixed. Tokens and repeated probe batches do not supply additional independent model replicates. Reserve one primary comparison and use Holm corrections for the secondary family of arm comparisons.

\clearpage
\subsection{Optimization, probing and reporting}
Table~\ref{tab:settings} gives the proposed training settings. The primary one-step intervention uses the SGD rule above, independently of learning-rate selection for the longer runs.
\begin{table}[ht]
\centering\small
\begin{tabularx}{\linewidth}{@{}>{\raggedright\arraybackslash}p{.23\linewidth}Y@{}}
\toprule
Quantity & Proposed value or selection rule\\
\midrule
Teacher training & AdamW~\cite{adamw}, one epoch, 16 examples per update, learning rate \(10^{-5}\), maximum sequence length 1,024. Supervise response tokens only.\\
Long student runs & 128 updates, eight inputs per task per update and two independent responses per input. Sample from the full distribution at temperature one. Save every eight updates, including the initial state.\\
Long-run optimizer & AdamW, \((\beta_1,\beta_2)=(0.9,0.95)\), numerical stabilizer \(10^{-8}\), zero weight decay and unit global norm clipping after pooling. No gradient clipping in the SGD probes.\\
Learning-rate grids & Prompt \(\{0.001,0.003,0.01\}\), weights \(\{1,3,10\}\times10^{-6}\), LoRA \(\{1,3,10\}\times10^{-5}\). Select by mean development accuracy after 32 pooled updates, break ties toward the smaller rate and restart.\\
Precision & FP32 master weights, log probabilities and gradient dot products. Use BF16 forward passes for the long runs. Repeat local probes in FP32 to identify changes lost to rounding.\\
Sensitivities & Prompt lengths 16, 64 and 256. LoRA ranks 1, 4 and 16 on query and value projections with scaling factor one. Report the actual trainable count. Repeat with task-routed supervision as a separate experiment.\\
\bottomrule
\end{tabularx}
\caption{\textbf{Planned settings.} The learning-rate grids have equal search cardinality. Prompt length, optimizer effects and teacher routing are separate interventions.}
\label{tab:settings}
\end{table}

Compute reverse KL by chunking over generated positions and using full-vocabulary log-softmax. When memory is limited, accumulate the equally weighted logit sum one teacher at a time. The KL to the normalized mean-logit teacher gives the correct pooled gradient. Restore the offset in Eq.~\eqref{eq:offset} when reporting the original scalar loss. For probes, retain the separate teacher gradients or recompute them on the same prefix tensors. Compute dot products blockwise before freeing buffers. Do not substitute an intersection of top-token sets in the exact checks.

For the contrast control, build \(a,r\) once per prefix from the two frozen teachers. Use \(\lambda\in\{0,1/2,1,2\}\), then test values just above and below each finite positive \(\lambda_H^\star\). Record the relative deviation of the pooled gradient from its value at zero, the error in Eq.~\eqref{eq:threshold}, and the residual of Eq.~\eqref{eq:finite}. Evaluate one step deterministically before testing trajectory agreement. Numerical deviations can grow over multiple sampled steps. Compare gradients on replayed common prefixes to separate roundoff from changes in visitation.

For cost comparisons, report teacher evaluations, generated and supervised tokens, accelerator type, total accelerator hours, peak memory, prompt prefill cost and inference latency. Include teacher fitting, learning-rate searches, discarded probes and all generated but invalid responses. A smaller trainable parameter count changes optimizer storage but still requires differentiation through the backbone. Present equal-update and equal-compute comparisons separately.

\clearpage
\section{Executable checks of the analytical examples}\label{app:checks}
The following Python 3 calculation uses only the standard library. The first loop checks pooled-gradient invariance, the transfer threshold and the finite-step identity for the two-prefix construction. The last loop checks the three-context regression counts. Its middle slope is the weight step. The calculation uses closed-form probabilities and requires no trained model or sample data.
\begin{verbatim}
from math import exp, log, isclose

def sig(z):
    return 1.0 / (1.0 + exp(-z))

def loss(z, t):
    p, q = sig(z), sig(t)
    return p*log(p/q) + (1-p)*log((1-p)/(1-q))

def pair_loss(z, a):
    return (loss(z[0], -2) + loss(z[1], -2*a)) / 2

for rho in (0.5, 2.0):
    for a in (0.0, 0.5, 1.0, 2.0):
        g1, g2 = (1+rho*a)/4, (1-rho*a)/4
        assert (g1+g2)/2 == 0.25
        assert g1*g2 == (1-(rho*a)**2)/16
        old, new = (0, 0), (-0.1, -0.1*rho)
        def change(t):
            return pair_loss(new, t) - pair_loss(old, t)
        cost = a*abs(sig(new[1])-0.5)
        assert isclose(max(change(a), change(-a)),
                       change(0)+cost, abs_tol=1e-12)

f = sig(-0.5)*(1-sig(-0.5))
step = (3/f)*(f/3)
for slope, lost in ((0.5, 0), (1.0, 1), (2.0, 2)):
    assert isclose(-0.5+step, 0.5)
    assert sum(slope*step > t for t in (0.75, 1.5)) == lost
\end{verbatim}

\end{document}